\pdfoutput=1
\documentclass[10pt]{article}
\usepackage[T1]{fontenc}
\usepackage{times}
\usepackage{microtype}
\usepackage[letterpaper,textwidth=5.5in,textheight=9in,top=1in]{geometry}
\usepackage{amsmath,amssymb}
\usepackage{booktabs}
\usepackage{graphicx}
\usepackage{xcolor}
\usepackage[font=small,labelfont=bf]{caption}
\usepackage[numbers,sort&compress]{natbib}
\usepackage[colorlinks=true,linkcolor=black,citecolor=black,urlcolor=black]{hyperref}
\hypersetup{
  pdftitle={BBM: Brain-Body Models for Real-Time Embodied Intelligence},
  pdfauthor={BitMiracle AI Lab: Haoran Lv, Yongchang Yu, Manqin Wang, Chengjin Ni}
}

\newcommand{\modelabbr}{BBM}
\newcommand{\cA}{\mathcal{A}}
\newcommand{\cD}{\mathcal{D}}
\newcommand{\cB}{\mathcal{B}}
\newcommand{\SIL}{\varnothing}
\newcommand{\DEFER}{\textup{\footnotesize DEFER}}
\newcommand{\bh}{\mathbf{h}}
\newcommand{\be}{\mathbf{e}}
\newcommand{\cc}{\,\|\,}

\newsavebox{\fitbox}
\newcommand{\fitwidth}[1]{\sbox{\fitbox}{#1}\ifdim\wd\fitbox>\textwidth\resizebox{\textwidth}{!}{\usebox{\fitbox}}\else\usebox{\fitbox}\fi}
\makeatletter
\renewcommand{\maketitle}{%
  \vbox{\hsize\textwidth\linewidth\hsize
    \vskip 0.1in \hrule height 4pt \vskip 0.25in \vskip -\parskip
    \centering {\LARGE\bfseries \@title\par}
    \vskip 0.29in \vskip -\parskip \hrule height 1pt \vskip 0.09in}
  \vskip 0.15in
  \begin{center}\large\@author\end{center}
  \vskip 0.2in}
\renewcommand\section{\@startsection{section}{1}{\z@}{-2.0ex \@plus -0.5ex \@minus -0.2ex}{1.0ex \@plus 0.3ex \@minus 0.2ex}{\large\bfseries\raggedright}}
\renewcommand\subsection{\@startsection{subsection}{2}{\z@}{-1.6ex \@plus -0.5ex \@minus -0.2ex}{0.5ex \@plus 0.2ex}{\normalsize\bfseries\raggedright}}
\renewcommand\paragraph{\@startsection{paragraph}{4}{\parindent}{0.6ex \@plus 0.3ex \@minus 0.2ex}{-0.5em}{\normalsize\bfseries}}
\renewenvironment{abstract}{\vskip 0.05in\centerline{\large\bfseries Abstract}\vspace{0.6ex}\begin{list}{}{\leftmargin=0.5in\rightmargin=0.5in\listparindent=0pt\itemindent=0pt\parsep=0pt}\item\relax}{\end{list}\vskip 0.5ex}
\makeatother

\title{BBM: Brain-Body Models\\for Real-Time Embodied Intelligence}
\author{BitMiracle AI Lab}

\begin{document}
\maketitle

\begin{abstract}
Autoregressive language models condition on a fixed input per turn and define no distribution over whether to act at a given moment. End-to-end embodied models couple cognition and motor control: action-space changes may require retraining, and running the full model on every observation slows response. We address both by organizing computation and learning by physical time scales: semantic decisions span sub-second to tens of seconds across devices, motor control needs millisecond, mechanism-specific feedback, and each receives learning signals at a different rate. We introduce the Brain-Body Model (\modelabbr{}), separating a cloud brain from edge bodies across a single timestamped, full-duplex event stream. Its main loop, the cerebellum, is a clock-driven decoder reading the active window and retrieved memories each tick to model a distribution over action sets: the empty set means silence, deferring to slow reasoning is a symbol in the same output space, and outcomes return asynchronously as events. The cerebrum (slow reasoning) and hippocampus (memory) share the same parameters. Bodies close control loops locally and learn continually during execution, leaving the brain unchanged as bodies attach, swap, or become skilled. Initialized from a 35B-class multimodal language model, our reference implementation realizes part of \modelabbr{} (implemented and design parts are marked). With only the cerebellum at 1 tick/s, all 420 silent ticks of 450 yield legal action sets within one period at 0.6\,s median latency (the 30 deferral ticks are illegal without the slow path). Connected to an event-level simulated phone and a simulated arm, one brain completes 30/30 trials each of mid-flight stopping and pre-attachment instructions; alone, a body raises new-scene grasp success from 64.6\% to 99.7\% in 144 executions.
\end{abstract}

\section{Introduction}

While a robot is moving, the user may revise an instruction. The model must read the revision during execution, decide whether to intervene, and interrupt the motion if necessary; at other moments, the right choice is to stay silent. Such scenarios require a probability distribution over whether, and how, to act at every moment. By contrast, a turn-based autoregressive language model~\citep{vaswani2017} conditions on the input fixed at the start of generation and assigns probabilities to tokens in sequence. The turn dictates when new input is read, and under synchronous interaction an unreturned call also blocks further generation. Neither convention defines a probability distribution over whether the model acts at a particular moment.

Embodied models face related timing and adaptation challenges. Vision--language--action models~\citep{brohan2023,black2024} map images and instructions directly to end-effector displacements or joint targets. Although commands within an action chunk can execute at high frequency~\citep{black2024}, incorporating a new observation into the next prediction still requires a full model inference. Fast--slow dual systems~\citep{helix2025,bjorck2025} decouple the rates of semantic reasoning and motor control, yet the two networks are typically trained jointly and frozen at deployment, so adapting to a new embodiment generally requires further training. Recent efforts train large models for cross-embodiment transfer~\citep{geminirobotics2025} or learn from deployment experience~\citep{pi2025pistar06}. Meanwhile, language-model planners~\citep{ahn2022,liang2022} and robot-use agents~\citep{li2026roboharness} specify actions at a higher level of abstraction, but they still decide turn by turn. When simulation advances in physical time during inference, both planning systems and end-to-end policies lose accuracy~\citep{ruabench2026}.

To shorten waiting, prior work has explored asynchronous generation within a turn~\citep{gim2024asynclm,ginart2024async}, non-blocking real-time function calls~\citep{geminilive2026}, and streaming execution of robot calls as decoding progresses~\citep{gong2025ghostshell}. These methods reduce blocking delays, but decisions remain triggered by individual calls rather than governed by a per-tick probability of acting. Streaming and full-duplex models go further by emitting output at every moment. In speech and video dialogue, Moshi~\citep{defossez2024} processes incoming speech while speaking, VideoLLM-online~\citep{chen2024} predicts frame by frame whether to respond, and duplex models represent silence with an idle token~\citep{zhang2024duplex}. Extending to embodiment, DuplexSLA decodes speech and structured actions on the same clock~\citep{zhang2026duplexsla}, ELLSA jointly generates text (or silence), speech, and motion in one-second chunks~\citep{wang2025ellsa}, and VITA-E emits control tokens---including stop---while a second instance continues listening~\citep{liu2025vitae}. These embodied models generate motion directly from internal state. By contrast, a Brain-Body Model (\modelabbr{}) specifies abstract actions at each tick: execution can span multiple ticks, and outcomes return asynchronously as events.

We organize the architecture around the time scales at which computation and learning actually occur in the physical world. Semantic decisions span sub-second to tens-of-second scales and can draw on observations from multiple devices, whereas motor control may require millisecond feedback and depends on the dynamics of a specific mechanism. The two also receive learning signals at different rates: task outcomes may be visible across devices, while a local controller observes a prediction error at every control step. This separation yields five placement principles (Section~\ref{sec:why}): latency-critical control loops and morphology-specific parameters remain on the body, cross-body knowledge and semantic decisions reside in the brain, and reasoning beyond a one-tick budget runs asynchronously in the cerebrum. For learning, updates occur where supervision arises and at the rate it becomes available, while later outcomes supply learning targets for earlier decisions on shorter time scales.

This division of labor is not fixed. Just as animals with simpler nervous systems rely primarily on innate reflexes and local circuits whereas those with more developed nervous systems delegate more behavior to the brain, the boundary in \modelabbr{} shifts with the brain's capability. As foundation models grow stronger, the brain takes on more decisions and the body fewer, while millisecond control loops remain on the body due to physical latency constraints.

Formally, we define the Brain-Body Model (\modelabbr{}) as an architecture that separates a cloud-based brain from one or more edge bodies across a single timestamped, full-duplex event stream. The \emph{cerebellum} serves as the brain's main loop, modeling at each clock tick a conditional distribution over action sets: the empty set denotes silence, and deferring to slow reasoning is a symbol in the same distribution. A non-empty set can dispatch concurrent actions across multiple bodies while requesting slow reasoning in the same tick, with outcomes returning asynchronously as events. The \emph{cerebrum} and the \emph{hippocampus} provide a slow-reasoning path and a memory path over the same parameters as the cerebellum. Each \emph{body} closes its control loops locally and learns from its own execution. Under this division, the brain retains its parameters and memory whenever a body is attached, swapped, or becomes more skilled.

In our reference implementation, the brain is initialized from a 35B-class multimodal language model. At one tick per second, 420 of 450 ticks produce a legal action set within one period at a median latency of 0.6\,s. Across 69 streams that should stay silent throughout, the cerebellum produces output on 11, whereas the same trunk polled per turn speaks on every one. Connected to an event-level simulated phone and a simulated arm, one brain completes all 30 trials each of stopping a motion mid-flight and of acting on an instruction issued before the body is attached; a blocking, turn-based agent with the same weights completes none. Without the brain, a body raises grasp success in a new scene from 64.6\% to 99.7\% in 144 executions.

Our contributions are as follows.
\begin{itemize}
  \item \textbf{The Brain-Body Model (\modelabbr{}).} We define a clock-driven sequence model architecture over a timestamped event stream whose output likelihood factorizes over ticks and paths, placing silence (the empty set) and deferral to slow reasoning in the same action-set distribution while hosting slow reasoning and memory as two additional paths over the same parameters.
  \item \textbf{Single-stream brain--body interface.} A full-duplex event stream is the sole interface between the cloud brain and edge bodies: the first-decision latency upper bound depends only on the tick period, one tick of compute, and one network round trip, and whether a body is attached, swapped, or becomes more skilled, the brain remains unchanged.
  \item \textbf{Time-scale placement principles.} Grounded in reaction-time bounds and the rate at which learning signals arise, we derive five principles that assign computation and learning across brain and body, enabling bodies to close control loops locally and learn from execution.
  \item \textbf{Reference implementation and validation.} We build a reference implementation to test key consequences of this design and explicitly distinguish what is implemented from what remains design (Section~\ref{sec:design}).
\end{itemize}

\section{The Brain-Body Model (\modelabbr{})}
\label{sec:arch}

\begin{figure}[t]
\centering
\includegraphics[width=\linewidth]{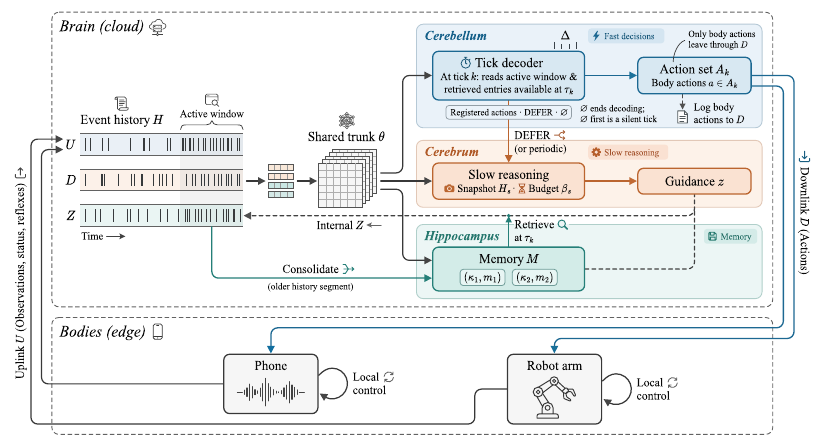}
\caption{The Brain-Body Model (\modelabbr{}). Tick $k$ begins at $\tau_k$. The cerebellum reads the active window and retrieved memories, then decodes $A_k$ over the current action space $\cA_{\tau_k}$ together with the silence and defer symbols. The cerebrum produces guidance $z$ from the snapshot $H_s$ at time $s$ under reasoning budget $\beta_s$. The hippocampus consolidates and retrieves entries in persistent memory $M$. Both paths write events to the internal channel $Z$. Uplink $U$ and downlink $D$ connect the brain and the local control loops (Figure~\ref{fig:body}).}
\label{fig:arch}
\end{figure}

A Brain-Body Model (\modelabbr{}) consists of a brain in the cloud and a set of edge bodies that can attach dynamically (Figure~\ref{fig:arch}), where the brain is a sequence model defining a distribution over a timestamped event stream. A forward pass proceeds in three steps. First, events are serialized into tokens and combined with the active window, retrieved memories, and history-derived state to form the conditioning snapshot $H_t$. Second, the trunk reads the snapshot with causal attention, reusing cached states for any unchanged prefix. Third, a path symbol at the end of the snapshot selects one of three computational paths over the shared parameters $\theta$; the paths differ only in compute budget, output destination, and allowed symbol set. The cerebellum is the brain's main loop, driven by a clock of period $\Delta$, decoding an action set at each tick over the current action space together with the silence and defer symbols. The cerebrum produces guidance under a larger budget and the hippocampus consolidates and retrieves entries in persistent memory; both write their outputs back to later snapshots as events.

Learning also takes place in two sites: the brain parameters $\theta$ are trained via supervision on the event stream (Section~\ref{sec:training}), whereas each body independently closes its local control loops and updates its own parameters during execution. Throughout this paper, the terms cerebellum, cerebrum, hippocampus, and body denote computational roles. The motor adaptation performed by the biological cerebellum is assigned here to the body~\citep{wolpert1998}, and we follow recent full-duplex interaction usage~\citep{gander2026} in assigning real-time decisions to the cerebellum and slow reasoning to the cerebrum.

\subsection{The Full-Duplex Event Stream}
\label{sec:stream}

An event $e=(t_e,\mathrm{src},\mathrm{type},x)$ records, in order, its timestamp $t_e\geq 0$ on a common clock, the body or path that produced it, its type, and its content (which may be text, an image, or an action with parameters). For each body $b$, the uplink $U_b$ carries observations, speech, status updates, and reflex reports to the brain, the downlink $D_b$ carries actions to the body, and the internal channel $Z$ carries deferrals, guidance, and memory events within the brain. Let $U$ and $D$ denote the unions of all uplink and downlink channels. By time $t$, the brain has received or produced $n(t)$ events, recorded in append order as the history $H_t$,
\[
H_t = (e_1,\ldots,e_{n(t)}), \qquad e_i\in U\cup D\cup Z,\qquad U=\textstyle\bigcup_b U_b,\quad D=\textstyle\bigcup_b D_b .
\]
The event stream has three properties. \emph{Full duplex}: uplink and downlink operate in parallel, so a body can report observations during execution and the brain can issue a new action while an earlier one is still in flight, with status and outcome events linked back to their calls by identifier (Section~\ref{sec:calls}). \emph{Causality}: a computation started at time $t$ conditions only on the snapshot of $H_t$ available then; events arriving later become visible only in subsequent snapshots, even if their timestamps precede $t$. \emph{Append-only}: events retain their original timestamps and stream positions. Whenever the window prefix is unchanged, the trunk reuses its cached prefix states and encodes new tokens incrementally, so for a fixed window length the incremental encoding cost scales linearly with the number of new tokens.

Let $\tau_k$ be the start of tick $k$ and $A_k$ the decoded action set, including any slow-reasoning request ($\DEFER$) issued at that tick. Indexing outputs of the other two paths by $j$, let $z_j$ be the generated guidance or memory entry and let its input $C_j$ consist of the path symbol and the relevant portion of the snapshot at start time $s_j$. Writing $\|$ for causal conditioning~\citep{kramer1998}, the joint output likelihood over the observation timeline factorizes as
\begin{equation}
p_\theta\!\left((A_k)_k,(z_j)_j \cc U\right) = \prod_k p_\theta(A_k\mid H_{\tau_k})\;\prod_j p_\theta(z_j\mid C_j).
\label{eq:factor}
\end{equation}
Conditioning on $H_{\tau_k}$ uses the active window, retrieved entries, and state derived from the history. Each factor depends only on the events and timing information visible when its computation began. Given the clock, history, and model, periodic triggers, window rules, and retrieval are all deterministic. Generated outputs enter the history upon completion, so an action can incorporate newly completed reasoning while another reasoning pass over an earlier snapshot continues in the background. In the factorization of Equation~\eqref{eq:factor}, our reference implementation directly supervises only the first product; direct supervision of the second remains design (Section~\ref{sec:training}).

\subsection{Cerebellum: Tick Decoding}
\label{sec:cerebellum}

Taking the start of a session as time origin, let $d_k$ be the full duration of tick $k$, from its start through dispatch and subsequent runtime processing. The cerebellum begins the first tick at $\tau_1=\Delta$, and subsequent ticks start at
\begin{equation}
\tau_{k+1} \;=\; \max\!\Big(\big(\lfloor \tau_k/\Delta \rfloor + 1\big)\Delta,\ \tau_k + d_k\Big).
\label{eq:clock}
\end{equation}
The first term is the next grid point after $\tau_k$, and the second is the completion time of the current tick. If computation overruns the grid point, the next tick starts immediately upon completion; once compute time permits, the clock resynchronizes to its grid. The cerebellum still runs when no new events have arrived, because the elapsed duration without events can itself inform a decision.

The symbol vocabulary at tick $k$ comprises the actions $\cA_{\tau_k}$ exposed by attached bodies (Section~\ref{sec:many}), the defer symbol $\DEFER$, and the terminator $\SIL$. Let $m_k=|A_k|$, counting $\DEFER$ when present and excluding $\SIL$. Ordering the set's elements canonically as $a_{k,1},\ldots,a_{k,m_k}$ and writing $a_{k,<j}$ for the prefix before position $j$, appending the terminator yields the autoregressive factorization
\begin{equation}
p_\theta\!\left(A_k \mid H_{\tau_k}\right) \;=\; \prod_{j=1}^{m_k+1} p_\theta\!\left(a_{k,j} \mid a_{k,<j},\, H_{\tau_k}\right),
\qquad a_{k,m_k+1}=\SIL .
\label{eq:set}
\end{equation}
Body actions are ordered lexicographically by their canonical serialization of body identifier, component identifier, action name, and parameters, with no duplicates; $\DEFER$ follows all body actions and precedes $\SIL$. In the design form, each conditional is restricted to legal continuations, assigning every set a unique sequence and probability (in the reference implementation, sets are decoded as text and checked by parsing after output; see Section~\ref{sec:training}). A leading $\SIL$ denotes the empty set ($m_k=0$), whereas a lone $\DEFER$ requests slow reasoning without emitting a downlink action.

At the first position, $\SIL$ is normalized alongside all other symbols in one distribution, so silent ticks during training directly supervise the silence probability. A non-empty set can specify concurrent actions within one body or across multiple bodies, and subsequent ticks can respond to partial feedback by continuing to wait, issuing new actions, or canceling actions in progress (Section~\ref{sec:calls}). Equation~\eqref{eq:set} defines a discrete-time marked point process~\citep{du2016rmtpp} in which each non-empty tick is an event marked by its decoded action set. Choosing the tick period has two immediate consequences. First, false outputs accumulate with the tick count: at one tick per second, even a 1\% per-tick false-output rate yields an expected 36 false outputs per hour. Second, on an equidistant grid, maintaining a constant expected rate of non-empty ticks per unit time requires the average probability of a non-empty tick to scale proportionally with $\Delta$.

Before decoding $A_k$, the cerebellum may generate $b_k \le \beta_f$ internal reasoning tokens; Equation~\eqref{eq:set} marginalizes over this internal sequence, and setting $\beta_f=0$ decodes directly. The tick period governs both the cadence of proactive opportunities to act and the waiting time for new observations. In an interrupt-enabled variant, marked events pull the next tick forward to the earliest moment the cerebellum is available~\citep{tabuada2007event}.

\subsection{Three Paths Share One Parameter Set}
\label{sec:paths}

The cerebellum, cerebrum, and hippocampus are not three separate models but three computational paths over the same parameters $\theta$, selected by a path symbol at the end of the input snapshot. Given an identical prefix, the paths reuse the same attention keys and values before decoding their respective continuations under distinct budgets. In training, all three paths share a single low-rank residual, which makes prefix reuse possible (Section~\ref{sec:training}). They differ in compute budget and output destination: the cerebellum writes actions to the downlink, whereas the cerebrum and hippocampus write to the internal channel to condition future snapshots.

\paragraph{Cerebrum.} The cerebrum is triggered either by a deferral request from the cerebellum or on a fixed period $T_s$. Given a snapshot $H_s$ and a larger reasoning budget $\beta_s>\beta_f$, the slow path generates guidance $z \sim p_\theta(\,\cdot\mid H_s,\,\beta_s)$ while the main loop continues ticking. Upon completion at $s'=s+d_s$, the guidance is written to $Z$ along with both timestamps $s$ and $s'$, allowing the cerebellum to judge from intervening events whether the guidance still applies. Guidance that remains valid can constrain decisions across multiple ticks, acting as a temporally extended subgoal~\citep{sutton1999}.

\paragraph{Hippocampus.} When the active window approaches $N_{\mathrm{w}}$ tokens, the hippocampus consolidates the oldest segment $H^{\mathrm{old}}$ into a text entry $m\sim p_\theta(\cdot\mid H^{\mathrm{old}})$, emitting a memory event on $Z$. Let $g_\theta$ denote the $d_\kappa$-dimensional pooled representation from the trunk. Persistent memory $M$ stores entries $m_i$ alongside their keys $\boldsymbol{\kappa}_i=g_\theta(m_i)\in\mathbb{R}^{d_\kappa}$. At tick $k$, the query $\mathbf{v}_k$ is the pooled representation of new events, and entry $i$ receives retrieval score $\ell_{k,i}=\mathbf{v}_k^{\top}\boldsymbol{\kappa}_i/\sqrt{d_\kappa}$. Given a retrieval budget of $r$ entries, the hippocampus selects the top $r$ by score and returns those not already in the active window as memory events over $Z$.

Memory entries record referents, names, preferences, commitments, and action outcomes, while joint trajectories and force profiles stay on the body; semantic records gathered through one body can therefore guide action selection on another. Each entry carries its write time and the time interval it summarizes: consolidation lowers the temporal resolution of older intervals while keeping unfulfilled commitments and unanswered questions as open entries. Following the indexing theory of episodic memory~\citep{teyler1986index}, keyframes are stored as short descriptions paired with pointers to the original events so that images can re-enter the window upon retrieval; because the underlying stream is append-only, these pointers never go stale. Analogous to retrieval-augmented generation~\citep{lewis2020} for external storage and complementary learning systems theory~\citep{mcclelland1995} distinguishing rapid episodic encoding from gradual weight updates, the hippocampus maintains addressable semantic records that remain accessible even as attached bodies change.

\subsection{Conditioning and State: In-Flight, Deferral, and Evaluation}
\label{sec:calls}

Alongside raw events, the cerebellum conditions on state derived from the history. Each body action $a_{k,j}$ creates a call with a unique identifier $\iota_{k,j}$, which subsequent status events carry throughout execution: accepted and running indicate an active call, completed, failed, and rejected are terminal, and cancellation is itself a call. Calls from different ticks can overlap in time, with each body deciding which calls its components may accept concurrently. Let $P_{\tau_k}$ be the set of identifiers for body calls still in flight at $\tau_k$ and pending deferrals, and for each $\iota\in P_{\tau_k}$ write $a_\iota$ for its action or $\DEFER$ and $t_\iota$ for its issue time. Whenever in-flight items exist, the snapshot appends a derived line $\mathrm{now}(\tau_k)$ reporting the current time and each item's elapsed wait time:
\begin{equation}
\mathrm{now}(\tau_k)\;=\;\Big(\tau_k;\ \big\{\,(\iota,\ a_\iota,\ \tau_k-t_\iota)\ :\ \iota\in P_{\tau_k}\,\big\}\Big).
\label{eq:now}
\end{equation}
This line is computed on the fly for the snapshot rather than appended to the stream. Conditioning on $H_{\tau_k}$ includes the tick time and this derived state, enabling the model to act on elapsed waiting times even when no new status event arrives.

Evaluation is also transmitted as an event. The brain may evaluate an execution several seconds after completion by referencing its call identifier, allowing the body to pair that outcome with the matching segment of its execution log for local learning (Section~\ref{sec:body}). Motor actions are formulated as goal states~\citep{feldman1986equilibrium}, such as reaching a position or grasping an object. Because re-issuing an action leaves its goal unchanged, the body treats an already achieved goal as satisfied and reports completion, allowing the cerebellum to re-issue a request before an earlier outcome returns. Furthermore, all downlink actions are generated exclusively by the cerebellum: guidance computed from snapshot $H_s$ arrives after duration $d_s$, and the cerebellum weighs it alongside events received since $s$ and any retrieved memories. Every downlink action therefore originates from the first product of Equation~\eqref{eq:factor}, with its conditioning snapshot separated from dispatch by one tick of compute.

\subsection{Representation of Time and Actions}
\label{sec:repr}

In the textual representation, each event is serialized as a header followed by its content. The header encodes timestamp, source, and type, a vision encoder maps images to tokens, and attach events provide action descriptions and parameter schemas. Given this context, a pretrained trunk can decode structured text over the active symbol set $\cA_{\tau_k}\cup\{\SIL,\DEFER\}$.

\paragraph{Temporal attention.} Tick decoding requires distinguishing ``how long ago'' from ``how many tokens ago'': two events may be separated by zero tokens or by thousands, whereas standard token-index positional encodings conflate elapsed time with sequence distance. Temporal attention instead uses physical time as the argument to rotary position encoding~\citep{su2021}. With event times and periods measured in seconds, queries and keys rotate in even time dimensions at angular frequencies $\nu_j=2\pi/T_j$, where periods $T_j$ follow a geometric progression from $T_{\min}$ to $T_{\max}$. The resulting inner product depends solely on the time difference $t_m-t_n$, independent of intervening token count. Reducing phases modulo $2\pi$ before casting to single precision preserves high-frequency accuracy over long sessions. Related rotary time encodings have been used in point processes~\citep{gao2024rothp} and in robot policies conditioned on capture and execution times~\citep{wang2026chronos}.

\paragraph{Action output head.} Whereas the action space varies with attached bodies, a trunk's vocabulary is fixed. The action output head separates choosing an action from naming it by encoding candidate action names with the trunk and supplying the candidate set at inference time, much like a pointer network~\citep{vinyals2015} selecting from a variable-size set. At each step, the candidate set $\mathcal{V}$ contains legal registered action names and special symbols. For each identified action name $a$, the trunk encodes its description---including body identifier, component identifier, and action name---into $\be_a=f_\theta(\mathrm{desc}(a))$, while silence and deferral have learnable embeddings $\be_{\SIL}$ and $\be_{\DEFER}$ in the same space. Given the final-layer hidden state $\bh$ and a learnable projection $W$, the head takes a softmax over $\mathcal{V}$, $p_\theta(a\mid\bh,\mathcal{V})\propto\exp(\bh^{\top} W\be_a)$. For body actions, the conditional in Equation~\eqref{eq:set} also includes the probability of generating the parameters given the selected action name. Attaching a body expands the candidate embedding set while leaving $W$ and $\theta$ untouched. Compared with text decoding, the output head enforces the legal-continuation constraint of Equation~\eqref{eq:set} by construction rather than relying on post-hoc parsing.

\subsection{Body: Metacomponents and Continual Learning}
\label{sec:body}

\begin{figure}[t]
\centering
\includegraphics[width=\linewidth]{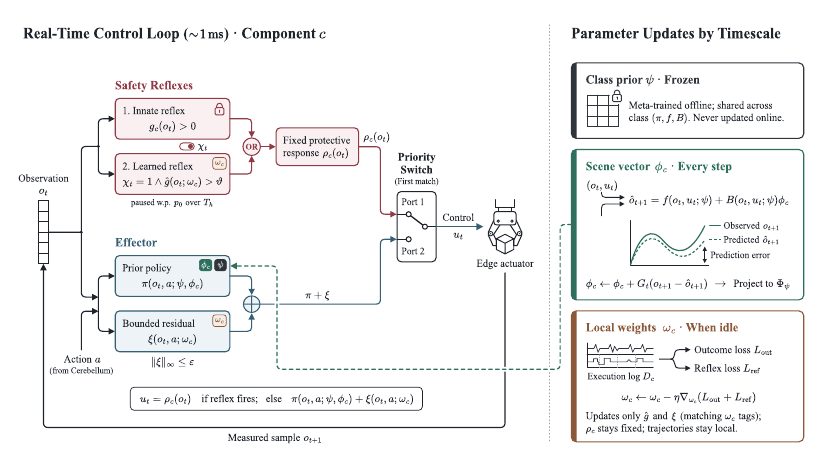}
\caption{Local control and learning in component $c$. Either reflex triggers the same protective response. If neither fires, the effector adds a bounded residual to the output of the prior policy. For an annotated interval of length $T_h$, the component sets $\chi_t=0$ (learned triggering paused) throughout the interval with probability $p_0$. Components of the same class share the frozen prior $\psi$. Each instance updates its scene vector $\phi_c$ at every control step and its local weights $\omega_c$ when idle. The curves are schematic.}
\label{fig:body}
\end{figure}

A motor controller often needs to close its loop within milliseconds, whereas a large semantic model deployed on a robot---such as Helix---reasons fewer than ten times per second~\citep{helix2025}. Local control also varies across mechanisms, loads, and environments. We therefore partition body parameters into three groups by update rate (Figure~\ref{fig:body}): class priors remain frozen after deployment, scene vectors track local dynamics at every control step, and instance weights accumulate experience across executions.

\paragraph{Metacomponents.} Each component instantiates a \emph{metacomponent} class, such as a hand, arm, mobile base, microphone, speaker, or screen. Each class specifies abstract actions with descriptions and parameter schemas, innate reflexes, and a prior $\psi$. Actions are defined by intended effect, such as grasping a specified object. Priors are meta-trained offline across instances varying in geometry, load, friction, and actuator parameters~\citep{finn2017maml}.

\paragraph{Control law.} Component $c$ maintains a $d_\phi$-dimensional scene vector $\phi_c\in\mathbb{R}^{d_\phi}$ and local weights $\omega_c$. At control step $t$, the effector maps observation $o_t$ and current action $a$ to a command using a prior policy $\pi$ conditioned on $\phi_c$~\citep{kumar2021rma} plus a residual $\xi$~\citep{silver2018residual}. Let $\chi_t\in\{0,1\}$ indicate whether learned triggering is enabled at step $t$. Whenever the innate trigger function $g_c$ is positive, or learned triggering is enabled and the score $\hat g$ exceeds threshold $\vartheta$, the component applies the protective response $\rho_c$:
\begin{equation}
u_t \;=\; \begin{cases} \rho_c(o_t), & g_c(o_t)>0 \ \lor\ \big(\chi_t=1 \land \hat g(o_t;\omega_c)>\vartheta\big),\\[3pt]
\pi(o_t,\, a;\ \psi,\, \phi_c) \,+\, \xi(o_t,\, a;\ \omega_c), & \text{otherwise}. \end{cases}
\label{eq:body}
\end{equation}
After executing a reflex, the component reports a reflex event. On the effector branch, the residual obeys a prescribed amplitude bound $\|\xi\|_\infty\leq\varepsilon$.

\paragraph{Fast adaptation.} The prior includes a forward model linear in the scene vector~\citep{oconnell2022neuralfly}, with base term $f$ and basis matrix $B$, predicting $\hat o_{t+1}=f(o_t,u_t;\psi)+B(o_t,u_t;\psi)\phi_c$. Let $G_t$ be a recursive least-squares gain with a forgetting factor~\citep{astrom1995adaptive}. Upon observing $o_{t+1}$, the component updates its scene estimate:
\begin{equation}
\phi_c \leftarrow \phi_c + G_t\big(o_{t+1}-\hat o_{t+1}\big).
\label{eq:fast}
\end{equation}
Each update uses the latest prediction error, and down-weighting older observations lets the estimate track changes in the scene.

\paragraph{Slow learning.} When idle, the component replays its execution log $\cD_c$ and updates $\omega_c$ at learning rate $\eta$ along the negative gradient of an outcome loss $\mathcal{L}_{\mathrm{out}}$ and a reflex loss $\mathcal{L}_{\mathrm{ref}}$. Here $\mathcal{L}_{\mathrm{out}}$ may be a squared-error loss targeting the corrections applied in practice and weighted by execution outcome~\citep{peters2007rwr}, where outcomes come either from local sensors or from the brain (Section~\ref{sec:many}). For an additive correction, the gradient can be estimated at the midpoint of paired opposite perturbations, yielding an update proportional to the outcome difference times the perturbation direction; Section~\ref{sec:trainbody} details the two-point estimator used in the reference implementation.

\paragraph{Reflexes.} Each metacomponent class fixes its innate reflex $(g_c,\rho_c)$---for example, stopping on unexpected contact or interrupting playback when the user speaks. Given a prediction horizon $T_h$, let $y_t=1$ if an innate reflex fires or the brain cancels the current action within the next $T_h$, and $y_t=0$ otherwise. The learned score $\hat g(o_t;\omega_c)$ estimates the probability of $y_t=1$ under binary log loss, allowing predictive cues to trigger the same protective response in advance~\citep{pavlov1927}. Because early intervention can suppress the very event that would supply a label, for each annotated interval of length $T_h$ the component pauses learned triggering ($\chi_t=0$) throughout the interval with probability $p_0$, and enables it ($\chi_t=1$) otherwise; innate reflexes are never affected by $\chi_t$.

\paragraph{Bounds and autonomy.} Let $\Phi_\psi$ be the Cartesian product of the scene-vector coordinate ranges seen during meta-training, centered so that $0\in\Phi_\psi$. After each update in Equation~\eqref{eq:fast}, the estimate is projected back onto $\Phi_\psi$. For any admissible $\phi_c$, the effector command deviates from $\pi(o_t,a;\psi,\phi_c)$ by at most $\varepsilon$ in infinity norm. The parameterization enforces $\xi(\cdot;0)=0$ and ensures the learned trigger condition is false at zero weights, so zeroing both $\phi_c$ and $\omega_c$ immediately restores the nominal prior and innate reflexes. If the estimate sits on the boundary of $\Phi_\psi$ while prediction error stays high, the component reports a potential model mismatch to the brain. Bodies report observations, call status, and reflexes asynchronously, so local effectors and reflexes continue enforcing control constraints through network outages or inference delays.

\subsection{One Brain, Many Bodies}
\label{sec:many}

\begin{figure}[t]
\centering
\includegraphics[width=\linewidth]{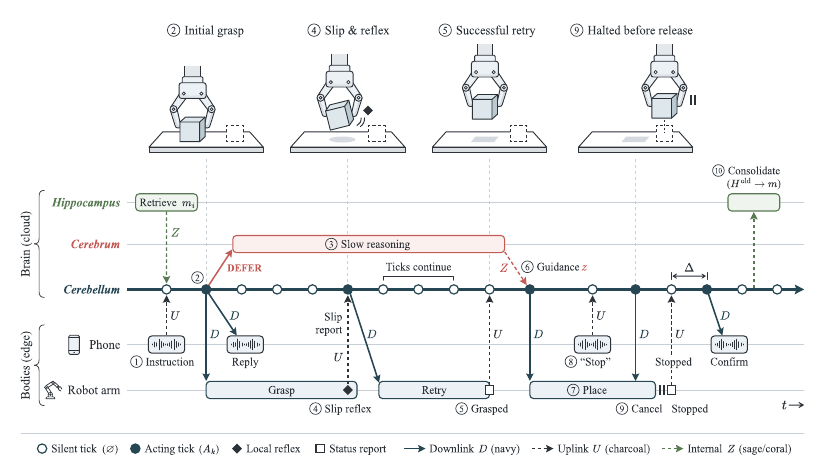}
\caption{Timing of one brain with two bodies. (1) The phone relays an instruction. (2) At the next tick the cerebellum reads the retrieved memory, replies through the phone, issues a grasp request, and defers to the cerebrum. (3) The cerebellum keeps ticking during slow reasoning. (4) The arm handles the slip by reflex and reports it. (5) The second grasp completes. (6) Guidance arrives. (7) The cerebellum requests a placement. (8) The user says stop. (9) The cerebellum cancels the placement and, after the arm reports a stop, confirms through the phone. (10) The hippocampus consolidates the episode.}
\label{fig:timing}
\end{figure}

Let $\cB_t$ be the set of bodies attached at time $t$. Each body $b$ exposes its components' action set $\cA(b)$, making the brain's action space the union $\cA_t=\bigcup_{b\in\cB_t}\cA(b)$: actions declared in an attach event enter on attach and leave on detach. Since each action belongs to a unique body, Equation~\eqref{eq:set} jointly chooses the action and the body that executes it. As attached bodies change, only the candidate set updates while $\theta$ and memory $M$ stay fixed. When one body replaces another, only the newly declared actions differ, and components of the same class start from the same prior to adapt locally to the new mechanism and scene. Evaluation events pair outcomes with call identifiers, and the supporting observation may originate from a different body: for instance, a phone can observe a cube slipping from the gripper of a camera-less arm, allowing the brain to mark that grasp as failed so the arm updates $\omega_c$ against its local execution log. Only outcomes cross the interface; trajectories remain on the arm. Figure~\ref{fig:timing} illustrates this concurrent coordination across a phone and an arm.

\section{Why Separate Brain and Body}
\label{sec:why}

The division of computation between brain and body rests on two quantities: the reaction time permitted after an observation arrives, and the rate at which the system receives learning signals. Below, we derive the latency bound, analyze where learning signals arise, and compare the resulting division against existing architectures.

\paragraph{Reaction latency.} Suppose an event reaches the brain at time $t$, and assume the next sampling retains it and responds to it. Let $\delta_{\mathrm{BBM}}$ and $\delta_{\mathrm{turn}}$ denote the latencies from $t$ to issuing the response under tick decoding and turn-based decoding, respectively. Assume each decision takes constant time $d$ and dispatches upon completion. By Equation~\eqref{eq:clock}, waiting for the next tick costs at most $\max(\Delta,d)$. Under synchronous decoding, the remaining duration $d_{\mathrm{rem}}$ of the current turn includes any remaining input processing, generation, and waiting for action execution. Hence
\begin{equation}
\delta_{\mathrm{BBM}} \;\le\; \max(\Delta,\, d) + d, \qquad\quad
\delta_{\mathrm{turn}} = d_{\mathrm{rem}} + d .
\label{eq:latency}
\end{equation}
When tick durations vary, letting $k>1$ index the first tick after the event arrives gives a latency of at most $\max(\Delta,d_{k-1})+d_k$. If that tick stays silent or defers, Equation~\eqref{eq:latency} bounds only the completion time of the first decision, and in-flight actions introduce no waiting term. For fixed $d$ and arrivals uniform in phase, the expected first-decision latency is $\max(\Delta,d)/2+d\geq 3d/2$, so lowering $\Delta$ below $d$ does not reduce this mean. With interrupts, the remaining compute of the current tick plus the next tick totals at most $2d$.

\paragraph{Computation per tick.} Suppose the active window holds $N\leq N_{\mathrm{w}}$ tokens, of which $n_k$ are new at tick $k$. Prefix reuse reduces per-layer attention cost for reading the window from $O(N^2)$ to $O(n_k N)$~\citep{pope2022scaling}. Given the prefix, let $d_{\mathrm{in}}(n_k)$ be the time from input processing to generating the first token, $\ell^{\mathrm{out}}_k$ the number of tokens in the serialized output including the terminator, $b_k\leq\beta_f$ the number of internal reasoning tokens generated, and $d_{\mathrm{tok}}$ the constant decode time per subsequent token. Model compute time up to the last generated token is then $d_k^{\mathrm{model}}=d_{\mathrm{in}}(n_k)+(b_k+\ell^{\mathrm{out}}_k-1)\,d_{\mathrm{tok}}$. In our first timing experiment with only the trained cerebellum running, all 420 legal silent replies were 9 tokens long, with time to first output token accounting for 80\% of model time and subsequent output tokens for the remaining 20\%.

\paragraph{Separation of time scales.} A loop latency $D_{\mathrm{loop}}$ introduces a phase lag of $\Omega D_{\mathrm{loop}}$ at angular frequency $\Omega$: at 1\,Hz, 250\,ms of latency already adds $90^\circ$ of phase lag. Let $d_n$ denote one-way network latency. Including transport, a brain-mediated decision takes at least $2d_n+d$, and meeting a deadline at arbitrary arrival phases also requires absorbing the tick wait in Equation~\eqref{eq:latency}. We therefore take the first-decision latency upper bound $D_{\mathrm{brain}}=2d_n+\max(\Delta,d)+d$ as the placement threshold: high-speed actuation and contact-control loops reside at the edge, while balancing loops are placed according to their latency tolerance.

\paragraph{Where learning happens.} At every control step, a body observes a prediction error tied directly to its current mechanism and scene, so updating $\phi_c$ locally exploits this signal at its native rate. Outcomes accumulated across many executions support slower updates to $\omega_c$, while dynamics shared across instances of a class inform the offline prior $\psi$. Evidence about users, tasks, and objects spans multiple bodies and is aggregated continuously by the brain through the event stream and memory.

\paragraph{Transfer across time scales.} Slow computation often has access to information unavailable to fast computation, suggesting two forms of cross-scale training. Within the brain, offline replay~\citep{wilson1994reactivation} allows the cerebrum to label each tick's action set using later outcomes and a larger reasoning budget, while the cerebellum learns to predict that set from the prefix visible at decision time. Within a body, subsequent cancellations or innate reflexes supply predictive labels for when early intervention is warranted. Both mechanisms supervise fast decisions using posterior information unavailable at prediction time, connecting to privileged-teacher distillation~\citep{chen2019cheating} and distilling deliberative generation into direct generation~\citep{yu2024distilling}.

\paragraph{Cost of combining brains and bodies.} Consider $N_{\mathrm{b}}$ cognitive models, $N_{\mathrm{e}}$ embodiments, and $N_{\mathrm{c}}$ metacomponent classes. Training every model--embodiment pair separately requires $N_{\mathrm{b}}N_{\mathrm{e}}$ training runs. With a shared action interface, each brain and each class prior is trained once, reducing offline training to $N_{\mathrm{b}}+N_{\mathrm{c}}$ runs. This qualitative count separates the cost of training shared parameters from local adaptation at deployment, and omits the engineering cost of the interface and metacomponent library.

\paragraph{Placement principles.} (i) Control loops that tolerate less latency than $D_{\mathrm{brain}}$ must close inside the body. (ii) Body parameters encode morphology and dynamics, while the brain retains what should remain valid after a body is swapped. (iii) Reasoning beyond a one-tick budget is carried out asynchronously by the cerebrum. (iv) Learning happens where its supervision arises, at the rate at which that supervision is available. (v) Later outcomes provide learning targets for earlier decisions on shorter time scales.

\paragraph{Moving the boundary.} The placement principles define the division for a given level of brain capability, and this boundary shifts in both directions as systems evolve. Upward, as model compute time $d$ and network round-trip time $2d_n$ shrink, $D_{\mathrm{brain}}=2d_n+\max(\Delta,d)+d$ decreases, allowing decisions that previously had to stay on the body for latency reasons to move up to the brain. Stronger foundation models similarly shift more contextual decisions to the brain, while millisecond control loops remain at the edge because they are bounded by physical latency rather than model capability. Downward, once a learned reflex is independently acquired across enough body instances, it ceases to be an individual adaptation and becomes shared experience for that class of parts, ready to be promoted to an innate reflex in the next version of the metacomponent.

\paragraph{Comparison across architectures.} Define semantic latency as the time from an event occurring at the edge to the resulting decision arriving at the edge, assuming the next input sample retains the event and that decision responds to it. Let consecutive input samples be separated by at most $P$, and let a single decision take at most $C$. Without extra queuing, waiting for a sample takes at most $P$, yielding a first-decision latency bound of $P+C$ at the edge and $P+2d_n+C$ through the cloud.

Under this framing, turn-based planners~\citep{ahn2022,liang2022} sit in the cloud class and rely on each embodiment to supply its own skills on attachment. Vision--language--action models~\citep{brohan2023,kim2024,black2024} operate at the edge, while the slow policy of a fast--slow dual system~\citep{helix2025,bjorck2025,geminirobotics2025b} may run at either the edge or the cloud; both require data collection and fine-tuning for a new embodiment as well as further training after deployment. In \modelabbr{}, for an event sent immediately by a body, the sampling interval is the gap between consecutive tick starts: for constant $d$, Equation~\eqref{eq:clock} gives $P=\max(\Delta,d)$, and setting $C=d$ recovers $D_{\mathrm{brain}}$. Attaching a new embodiment requires only declaring its local actions, and post-deployment learning takes place inside the body.

\section{Training and Reference Implementation}
\label{sec:training}

\subsection{Brain}

The brain is initialized from Qwen4-35B-A3B~\citep{qwen2026}, an open-weight multimodal language model accepting text, images, and video. All three paths share these weights: the cerebellum runs with internal reasoning disabled ($\beta_f=0$), whereas the slow and memory paths run with reasoning enabled. We freeze the trunk and train a rank-8 low-rank residual ($\alpha=32$)~\citep{hu2021} on linear layers outside the routed experts, totaling 27.55M trainable parameters. Sharing this single residual across all three paths is the prerequisite for prefix reuse in Section~\ref{sec:paths}.

Each training example pairs a prefix of a recorded event stream with the target action set for the next tick. Screen recordings are sampled on the tick, supplying either a new frame or a ``no change'' notice (the majority case), alongside user text, device actions, and status updates. All recordings depict pointer-and-keyboard interaction with graphical interfaces; none contain a robotic arm. The 1,154 training windows are drawn from 835 recordings: 535 script-generated web sessions, 237 desktop recordings from VideoCUA~\citep{jian2026cuasuite} each rendered in two ways, and 63 script-generated interface sessions (three variants across 21 scenes); 82 of these windows are duplicates of rare classes. Of the 4,565 ticks included in the loss, 52.1\% have an empty target set.

Training proceeds in two stages. The first stage minimizes per-tick negative log-likelihood, downsampling the majority silent ticks and oversampling windows from rare classes. During offline replay, the same trunk runs with reasoning enabled, reads each tick's visible prefix, and proposes candidate action sets---selecting $\DEFER$ when further reasoning is needed and $\SIL$ when no action is warranted---while the cerebellum learns to reproduce these decisions with reasoning turned off.

The second stage applies preference alignment to pairs of serialized replies for the same prefix, scored in the same text space with a length-normalized SimPO objective~\citep{meng2024}. Rejected replies come from three error categories: illegal event combinations, ordering, or formatting; extraneous or missing actions; and calls with incorrect locations or names as well as inaccurate memory writes. Because per-tick training on recorded streams amounts to behavior cloning, we propose closing the loop with a scripted body to augment the training set with streams executed by the model's own actions and outcomes returned at realistic latencies~\citep{ross2011dagger}.

\subsection{Body}
\label{sec:trainbody}

Bodies are trained independently of the brain and of one another. Our experiments use two body types. The phone is simulated at the event level, sending transcribed text on the uplink and receiving speech announcements and display text on the downlink with no learnable parameters (microphone capture, speech recognition, and audio playback lie outside our measurements). The arm is simulated in MuJoCo~\citep{todorov2012} with arm and gripper components, exposing a compact set of abstract actions (reach, grasp, place, and stop) and an innate reflex that halts motion on unexpected contact. In the one-brain-many-bodies experiments, we begin with a three-prismatic-axis arm and swap in a second arm with three revolute joints and one lift axis; both carry two-finger grippers and manipulate 40\,mm, 75\,g cubes by friction.

In our meta-training formulation, index component instances by $i$ and let $\mathcal{T}_i$ be the transition samples $(o,u,o')$ of instance $i$. The prior $\psi$ minimizes the sum of prediction loss and task loss evaluated at the minimum-norm least-squares solution $\phi_i^\star(\psi)$, differentiating $\phi_i^\star(\psi)$ with respect to $\psi$ where the resulting matrix has locally constant rank. In the body-learning experiments, we fix the factory controller selected in development trials and learn a two-dimensional correction $\omega_c$ over 144 executions per skill. Given a standard Gaussian direction $v$ and perturbation scale $\sigma$, let $r_+$ and $r_-$ be the binary outcomes at $\omega_c+\sigma v$ and $\omega_c-\sigma v$; averaging $(r_+-r_-)v/(2\sigma)$ across paired perturbations estimates the gradient of the Gaussian-smoothed success rate, which we follow via gradient ascent. This corresponds to slow learning of the outcome term with loss equal to the negative smoothed success rate.

\subsection{Hardware and Training Time}

The brain runs on four NVIDIA RTX 3090 GPUs using 8-bit floating-point weights and a prefix state cache. The low-rank residual is trained on rented RTX 4090 GPUs: stage one uses two GPUs for 53 minutes, and stage two uses one GPU for 8 minutes including validation. Body simulation and learning run solely on CPUs. Because brain and bodies execute on the same host, our measurements exclude inter-host network transfer time.

\subsection{Design, Implemented, and Untested}
\label{sec:design}

The reference implementation realizes the timestamped, full-duplex event stream and tick loop of Section~\ref{sec:arch}. Specifically, the implemented parts include sharing the trunk and low-rank residual across all three paths (distinguished by path symbol, prompt, and reasoning switch, with only the cerebellum writing to the downlink), the simplified summary line for in-flight items, explicit deferral with independent slow-path requests, text and image retrieval from memory, and direct memory writes by the cerebellum. Time and actions are encoded as text, and action sets are decoded as text sequences whose legality is checked by post-output parsing rather than constrained during decoding. Cerebellum supervision comes from the same trunk's reasoning-on annotations (filtered through scripted scenes), scripted targets, and logged actions, while the slow and memory paths rely on the trunk's existing reasoning capabilities.

The remaining components are still design and await future implementation and testing: direct supervision of the second product in Equation~\eqref{eq:factor}, the structured temporal representation, the action output head, memory attention, clock with interrupts, uplink gating, idempotent acceptance, closed-loop training, evaluation actions, cross-body supervision, and---on the body side---metacomponent priors, the amplitude bound $\varepsilon$, fast adaptation, and learned reflexes.

\section{Preliminary Validation}
\label{sec:results}

The experiments below test several measurable consequences of our design as supporting evidence. Unless otherwise noted, the brain runs on four RTX 3090 GPUs with no competing load on the model service, and brain and bodies share a single host. Table~\ref{tab:main} summarizes the main results.

\subsection{Real-Time Decisions}

Timing experiments replay recorded event streams in real time at $\Delta=1$\,s across three overlapping 150-second segments of a single recording, each comprising 150 scheduled grid points (450 ticks total: 420 requiring silence and 30 requiring deferral to the slow path), with one run per configuration. \emph{Latency} is measured from a tick's scheduled grid point to runtime completion, and a tick finished within one period with a legal output counts as \emph{on time}. Of the 450 ticks, the trained cerebellum processes 420 on time with a legal action set---exactly the 420 that should stay silent---at a median latency of 625\,ms and a 95th percentile of 843\,ms; the remaining 30 ticks request deferral and yield illegal action sets when only the cerebellum is enabled. On the same clock, the untrained trunk achieves the same 93.3\% on-time rate at a 573\,ms median latency. Training does not alter the on-time rate, and the trained cerebellum's median latency is 52\,ms higher; because each is a single run, we have not isolated the cause of this difference. Two additional cerebellum-only runs process 419 and 408 ticks on time. As a baseline, a turn-based polling model polls once per second and skips a grid point if the previous request has not returned (counting skipped points as not on time), seeing only the current frame and most recent utterance without history, timestamps, or action formatting; it is on time for 49.1\% of the 450 grid points.

\emph{False-output rate} is the fraction of streams that should remain silent throughout on which the model emits any speech or deferral, measured on fixed grid points spaced one per 16 seconds of video. On the 69 silent streams of InteractionBench~\citep{song2026interactionbench} (687 ticks), the ticked trained cerebellum produces output on 11 streams (11/69, or 15.9\%; 11 ticks total, 1.6\%), compared with 15 streams (20 ticks, 2.9\%) for the untrained trunk. By contrast, the turn-based polling model outputs on every stream, and polling with history---which reads the same window and timestamps as the ticked model---likewise outputs on every stream: history alone does not teach a turn-based model when to stay silent. If these per-tick rates held at one tick per second, the trained cerebellum and untrained trunk would correspond to roughly 58 and 105 false outputs per hour, respectively (not directly measured at a one-second cadence).

\emph{Decision F1} is the macro-averaged F1 across five per-tick binary labels (silence, speech, deferral to the slow path, action call, and memory write) over 100 held-out event streams (3{,}860 ticks total), with reference labels given by the scene-generation scripts. Against this scripted reference, training raises decision F1 from 0.735 to 0.832. On 200 proactive-alert videos~\citep{wang2025}, the share of videos whose first utterance lands inside the annotated window improves from 50.0\% for the untrained trunk to 63.5\%, whereas the turn-based polling baseline reaches only 25 videos (12.5\%).

\subsection{One Brain, Many Bodies}

One brain (sharing a single parameter set and memory) is connected simultaneously to an event-level simulated phone and a simulated arm, with all instructions issued through the phone. Each task runs for 30 trials with randomized cube positions, target zones, and instruction times, rotating across six instruction phrasings; simulation advances in real time during model computation, and success is determined from recorded physical state. The brain's adaptation data contain no robotic arm, so the arm's actions are encountered for the first time upon attachment. Grasp-and-place on instruction, stopping mid-flight, and acting on an instruction issued before the arm attaches each achieve 30/30 success. Mid-flight stopping succeeds in all 30 trials on both arms, with median stop latencies of 1{,}050\,ms on the first arm and 942\,ms on the second (range 577--1{,}561\,ms). Disabling the memory path drops pre-attach instruction success to 0/30. Across all 373 calls received by the arms, 73 are issued while another call is still in flight: 60 stops and 13 placements issued during an active grasp, which the body rejects.

As a baseline, we evaluate a turn-based tool-calling agent~\citep{yao2023react} with the same weights, invoked once per utterance and per tool result and blocking until each tool returns (run on four RTX 4090 GPUs). On grasp-and-place, it succeeds in 28/30 trials with the untrained trunk and 30/30 with the trained weights, but across 120 stop trials it never issues a single stop, and instructions issued before attachment are never executed.

\subsection{Learning in the Body}

Here abstract actions are issued by a fixed script, keeping the downlink identical before and after practice. The body is a seven-joint simulated arm with a two-finger gripper whose position readings carry an unknown systematic bias, and it learns a two-dimensional position correction over 144 executions. Each reported row averages five learning seeds, with each seed evaluated before and after practice on 200 held-out positions (1{,}000 paired trials per row). In the first scene, placement tolerance (10\,mm) is smaller than the systematic bias (11.7\,mm), and practice raises placement success from 25.4\% to 98.1\%; grasping is insensitive to that bias, improving from 99.0\% to 100.0\%. In a new scene with different objects, friction, and bias, the body relearns from factory settings and lifts grasp success from 64.6\% to 99.7\%.

\begin{table}[!htb]
\caption{Main results of the preliminary validation. On-time rate and latency are measured on three overlapping segments of a single recording, one run per configuration; false outputs are measured on fixed grid points, one per 16 seconds of video, with both per-stream and per-tick proportions reported. Latency quantiles are computed by nearest rank over ticks actually executed. The untrained trunk and the trained cerebellum use the same event stream and action space.}
\label{tab:main}
\centering\small
\setlength{\tabcolsep}{4pt}
\fitwidth{%
\begin{tabular}{@{}ll@{}}
\toprule
Experiment & Main results and comparison \\
\midrule
Real-time decisions (450 ticks) & On-time rate 93.3\%, latency 625 / 843\,ms (p50 / p95); untrained trunk 93.3\%, 573\,ms; polling 49.1\% \\
Silent streams (69 streams, 687 ticks) & False output 11/69 streams (15.9\%), 11/687 ticks (1.6\%); decision F1 0.832 (untrained 0.735) \\
One brain, many bodies (30 trials per task; 30 stops per arm) & All three tasks 30/30, median stop latency 1{,}050 / 942\,ms; turn-based agent stops 0/30, grasp-and-place 28/30 \\
Learning in the body (144 executions, mean of five seeds) & Place 25.4$\to$98.1\%, grasp 99.0$\to$100.0\%, grasp in new scene 64.6$\to$99.7\% \\
\bottomrule
\end{tabular}}
\end{table}

\section{Discussion and Conclusion}

We have introduced the Brain-Body Model (\modelabbr{}), a real-time embodied architecture with neither conversational turns nor separate training and deployment phases for bodies. The cloud brain is a clock-driven decoder whose likelihood factorizes over ticks: silence and concurrent actions are native to the output space, actions and computation do not block each other, and slow reasoning and memory run as two additional paths over the same parameters. Each edge body is composed of a small set of metacomponents equipped with a frozen prior, a few learnable parameters for continual online adaptation, and both innate and learned reflexes. Governed by five placement principles, every computation and learning process sits at its natural time scale, enabling one brain to drive multiple bodies on a shared timeline while leaving the brain unchanged as bodies attach, swap, or become skilled.

Our reference implementation realizes only part of this architecture, and our validation carries clear boundaries. On the brain side, the cerebellum shares a model service with the slow path and other load without scheduling priority, so ticks can be delayed; the timing measurements in Section~\ref{sec:results} were collected with only the cerebellum running, leaving concurrent slow-path latency unmeasured. Cerebellum supervision relies on reasoning-on annotations from the same trunk, scripted targets, and logged actions. In a ten-trial-per-task ablation, removing the slow path leaves all three task counts unchanged, indicating that none of the tested tasks strictly requires slow reasoning. Arm performance also relies on the trunk's existing understanding of action descriptions, cross-session memory is evaluated only on a single-instruction task, the real-time and multi-body comparisons are single runs without confidence intervals, and same-task comparisons against published streaming models remain future work.

On the body side, all experiments are conducted in simulation and cover only a single component, two parameters, and idle-replay slow learning under a fixed script, without comparison to a direct-calibration baseline; meta-trained priors, fast adaptation, and learned reflexes remain design. Fundamentally, brain reaction time is lower-bounded by one tick of compute plus one network round trip: interrupts can remove tick wait, not the round trip.

As foundation models grow stronger and faster, the brain--body boundary will continue shifting upward while millisecond control loops remain at the edge. Four directions follow naturally. First, promote reflexes independently acquired across many instances to innate reflexes in the next version of that metacomponent class, turning individual adaptations into class-level priors. Second, enable cross-body reflexes and emergency stops so that a hazard observed by one body can halt another. Third, align the spatial frames of different bodies so that ``here'' refers to the same physical location on a phone's screen and an arm's tabletop. Fourth, have bodies report action confidence in their status reports so the brain can allocate tasks across bodies accordingly. We plan to deploy \modelabbr{} onto physical bodies and jointly train all three paths on larger event-stream datasets.

\section*{Authors}

Haoran Lv, Yongchang Yu, Manqin Wang, and Chengjin Ni (BitMiracle AI Lab).

\end{document}